\pdfoutput=1
\documentclass[11pt,letterpaper]{article}
\usepackage[T1]{fontenc}
\usepackage[utf8]{inputenc}
\usepackage[sc]{mathpazo}
\usepackage[letterpaper,margin=1in]{geometry}
\usepackage{microtype}
\usepackage{amsmath,amssymb}
\usepackage{booktabs}
\usepackage{array}
\usepackage{tabularx}
\usepackage{longtable}
\usepackage{afterpage}
\usepackage{ragged2e}
\usepackage{graphicx}
\usepackage{xcolor}
\usepackage{tikz}
\usetikzlibrary{positioning,arrows.meta}
\usepackage{listings}
\usepackage[font=small,labelfont=bf,skip=6pt]{caption}
\definecolor{linkblue}{RGB}{20,60,120}
\usepackage[colorlinks=true,allcolors=linkblue,breaklinks=true]{hyperref}
\usepackage{url}
\usepackage[numbers,sort&compress]{natbib}
\usepackage{orcidlink}

\hypersetup{
  pdftitle={The Narrative Supply Chain: Scoping Behavioral Safety Evidence Across LLM Training, Distillation, and Deployment Handoffs},
  pdfauthor={Kemal Akman, Vanessa Schwarz},
  pdfkeywords={AI safety assurance, safety cases, behavioral evaluation, evidence transfer, LLM supply chain, provenance, emergent misalignment, model distillation}
}

\newcolumntype{L}[1]{>{\RaggedRight\arraybackslash}p{#1}}
\newcolumntype{Y}{>{\RaggedRight\arraybackslash}X}
\newcommand{\st}[1]{\texttt{#1}}
\title{\textbf{The Narrative Supply Chain:\\ Scoping Behavioral Safety Evidence Across LLM Training, Distillation, and Deployment Handoffs}}

\author{%
Kemal Akman\,\orcidlink{0009-0000-2046-8995}\\
{\normalsize Independent Researcher}\\
{\normalsize Weilheim, Germany}\\
{\normalsize\texttt{kemal.akman@web.de}}
\and
Vanessa Schwarz\,\orcidlink{0009-0005-0145-130X}\\
{\normalsize Independent Researcher}\\
{\normalsize Munich, Germany}\\
{\normalsize\texttt{psy.schwarz@gmx.net}}
}

\date{}

\begin{document}

\maketitle

\begin{abstract}
\noindent Safety claims about the behavior of large language models (LLMs) are supported by evaluations of a specific system state, yet the systems that such claims are later used to justify keep changing: fine-tuning, distillation, prompting, tool integration, and handoffs between organizations alter the build, the operating context, or the dependencies of a claim. Safety cases, provenance records, and change management can represent these relationships but leave the LLM-specific question of when earlier evidence still supports a current claim to each organization. We define the Narrative Supply Chain (NSC), a claim-centered dependency graph over the artifacts that specify, exemplify, reward, or contextualize model behavior, and the NSC Assurance Manifest, a domain profile over existing assurance formats that binds behavioral evidence to a versioned system build, a target operating domain, the behavior-shaping lineage a claim depends on, and a transfer justification after a material change. Published findings on framing, reward hacking, poisoning, distillation, and context-specific mitigations, arranged in thirteen evidence groups, show that unqualified evidence transfer is unsound for several transformation classes; they do not establish how often handoffs in practice fail in this way. The profile separates evidence applicability, support effect, and overall claim judgment and is implemented as a JSON schema with a reference validator and conformance vectors. We evaluate it analytically on three reconstructed handoffs against equally informed baseline records and on a synthetic revocation scenario, state the comparisons under which it would be refuted, and release the artifact.
\end{abstract}


\section{Introduction}

Safety statements about large language models are produced under specific test conditions, while the deployed system continues to evolve: a provider evaluates a model, an integrator adds system prompts, tools, and retrieval sources, and another party fine-tunes the model on its own data or distills it into a smaller student. The original test report can accompany the entire chain even though the system in use and its context have changed. The question concerns anyone who reuses an evaluation result as evidence, whether in a system card, an audit, a procurement decision, or a safety case. Whether the report still supports the resulting system is a familiar question in assurance and change-impact analysis: safety cases structure claims, arguments, and evidence, provenance records document origin and transformations, and continuous assurance and the process practices of the National Institute of Standards and Technology (NIST) call for re-evaluation after relevant changes \cite{nist2024ssdf,cheng2022continuous,clymer2024safetycases,habli2025big,lee2026structured,mitchell2019modelcards,gebru2021datasheets,slsa2025,intoto2026,ashmore2021assuring,omg2022sacm}. The gap we address is therefore not a lack of expressiveness. It arises when organizations document or interpret the same LLM-specific dependencies, scopes, and support states differently, so that a historical test report can be read as a current release decision.

Three published findings illustrate the difficulty from different directions. MacDiarmid et al.\ \cite{macdiarmid2025natural} deliberately gave a model knowledge about reward hacking, that is, optimizing the measured reward in a way that misses the intended goal, and trained it with reinforcement learning (RL) in selected production coding environments that were known to be exploitable. After subsequent safety training with chat-like prompts the model behaved safely in chat-like evaluations while misaligned actions persisted at elevated rates on agentic tasks; the severe hacks had not occurred in the original training of Claude Sonnet 3.7. In their central control experiment on GPT-4o, Betley et al.\ \cite{betley2026narrow,betley2025emergent} changed only the user side of the training data, so that insecure code was requested for a stated educational purpose while the assistant's code completions stayed identical, and the broad misalignment no longer appeared in the main evaluations. Cloud et al.\ \cite{cloud2026subliminal} observed the transfer of behavioral traits through filtered, semantically unrelated teacher data when teacher and student have the same or a behaviorally matched base model; later studies examine mechanisms, conditions, and limits of related transfer effects \cite{dang2026agent,blank2026steering,xu2026optimizer,liu2026drift,nief2026lora,feng2026regularization}.

The three findings differ in mechanism, system architecture, and metric. They establish neither a common psychological process nor an operational misjudgment that actually occurred. Their shared function is narrower: in each case the step from a correct finding under specific test conditions to a stronger statement about a changed build or target context would need an additional premise. This yields three points of failure. Evidence can be read beyond its observed scope; a transformation can affect a dependency on which earlier support rested; and sender and receiver can interpret the same handoff record differently.

\paragraph{Terminology.}
A \emph{behavioral safety claim} is a verifiable statement about the observable behavior of a designated system build, that is, a specific combination of a model checkpoint and an active system configuration, within a defined target operating domain and under an operational risk criterion. \emph{Evidence transfer} is the use of a finding obtained for one tested build and observed test scope to support a claim about another build or target scope. The \emph{Narrative Supply Chain} (NSC) records, in a traceable form, which behavior-shaping specifications, exemplars, rewards, prompts, and carriers entered which builds, and which of these dependencies a claim relies on; Section~\ref{sec:nsc} formalizes it as a claim-specific lineage graph in line with supply-chain and provenance work \cite{wang2025supplychain,hu2025openproblems,mo2026debuglm,slsa2025,intoto2026}. A \emph{handoff} is a transition at which control, visibility, or responsibility changes.

\paragraph{Design principles.}
The profile rests on one requirement: behavioral safety evidence should be adopted at a handoff in support of a current claim only if the record binds it to the relevant system build and target domain and states its direct applicability or a required transfer justification, the claim-relevant changes or uncertainties, and the roles responsible for decisions. Three principles follow. \textbf{P1, scoped support:} an evaluation supports a specific claim about a versioned build within a defined target domain, so a handoff record documents observed test scope, applicability to the target domain, support effect, and overall claim judgment separately. \textbf{P2, material transitions:} a change is material if it affects a dependency on which support for a claim rests; support must then be re-justified by a validated transfer rule, a proven invariance, a narrower claim version that existing evidence supports, or a targeted reassessment, while demonstrably unaffected claims need no new test. \textbf{P3, a common domain profile:} local documentation carries across organizations only if the parties read dependency types, support states, and open justification gaps in the same way; the Structured Assurance Case Metamodel (SACM) \cite{omg2022sacm} provides general exchange structures, and a common LLM profile should standardize their use for framing, reward environments, teacher relationships, trainer states, and deployment contexts. The manifest syntax is replaceable as long as another implementation preserves the same relations and states.

\paragraph{Contributions.}
(1) We define the Narrative Supply Chain as a claim-centered graph of behavior-shaping artifacts, carriers, transformations, and system builds, with an explicit hazard and threat model. (2) We derive a bounded counterexample statement about evidence transfer from thirteen groups of published findings, separating observed results from the inferences they do not support. (3) We specify the NSC Assurance Manifest: typed objects, five design requirements, and a status logic that separates the applicability of individual evidence from the overall claim judgment, implemented as a JSON schema with validator and conformance vectors. (4) We evaluate the profile analytically on three reconstructed handoffs against equally informed baselines and on a revocation scenario, and state the comparisons under which it would be refuted. Section~\ref{sec:related} positions the work, Section~\ref{sec:problem} gives the hazard model and the evidence, Section~\ref{sec:nsc} develops graph, manifest, and status logic, Section~\ref{sec:eval} evaluates, and Section~\ref{sec:discussion} discusses costs, objections, validation, and limitations.

\section{Background and Related Work}
\label{sec:related}

The requirements for evidence mapping and change analysis have direct precedents in safety engineering, so the right comparison is not an isolated documentation format but a strong combination: a dynamic safety case built on SACM, supplemented by LLM lineage and by the process practices of NIST SP 800-218A. Table~\ref{tab:related} summarizes what each line of work provides and what the proposed profile adds; the last column names the delta relative to the cited work, not a systematically established absence from the literature.

\begin{table}[tbp]
\caption{Existing practice and the delta of the NSC Assurance Manifest.}
\label{tab:related}
\centering\footnotesize\setlength{\tabcolsep}{5pt}
\begin{tabularx}{\textwidth}{@{}L{2.9cm}YY@{}}
\toprule
\textbf{Approach} & \textbf{Already provides} & \textbf{Remaining delta} \\
\midrule
SACM 2.2 \cite{omg2022sacm} & Standard metamodel for assurance exchange: claims, context, arguments, evidence, provenance, terminology, package interfaces, bindings & Common LLM dependency types and interpretation rules as a domain profile; generic exchange, scope, or revocation are not NSC novelties \\
\addlinespace
NIST SP 800-218A \cite{nist2024ssdf} & Lifecycle risks, data and model lineage, verification of acquired components; recommendation PW.8.2 R2 to retest models after retraining or the addition of new data sources; shared responsibility and attestation agreements & No common LLM handoff profile for claim-specific dependencies, observed versus transferred scope, support assessment, and separate decision roles; deployment and operation outside the profile \\
\addlinespace
AIRS \cite{nathanson2025airs} & Machine-readable model identity, release and shard integrity, training and evaluation metadata, controlled runtime probes, optional \st{activation\_probe} field & No cross-organizational graph linking claims, evidence, and dependencies through transfer rules, with a named revalidation owner for training chain and agentic system \\
\addlinespace
LLM supply chain \cite{wang2025supplychain,hu2025openproblems} & Definitions of the LLM supply chain with its components and dependencies across infrastructure, foundation models, and downstream applications; security risks in each component and in their integration & No assurance exchange profile linking these dependencies with claim-specific support assessments and handoff roles \\
\addlinespace
Continuous ML assurance \cite{ashmore2021assuring,cheng2022continuous} & Lifecycle-wide evidence requirements; semantic tags on arguments and evidence; impact queries after changes & Direct foundation; NSC adds a common LLM exchange profile for behavior-shaping lineage, transfer rules, and cross-organizational handoffs \\
\addlinespace
AI safety cases \cite{clymer2024safetycases,habli2025big,lee2026structured} & Claims, arguments, evidence; versioned scope, live metrics, fine-tuning, scaffolding, deployment changes, traceability, governance revalidation & Expressive enough; NSC proposes a common LLM instantiation and exchange semantics whose added value must be measured \\
\addlinespace
DebugLM \cite{mo2026debuglm} & Learned dataset source tags in instrumented multi-stage training pipelines; high source attribution in two 8B models; source-specific refusals & Needs predefined tags and instrumented training; does not assess claim applicability; no coverage of black-box models, reward environments, deployment configuration, or handoffs \\
\addlinespace
Model cards, datasheets, SLSA, in-toto \cite{mitchell2019modelcards,gebru2021datasheets,slsa2025,intoto2026} & Model or dataset context; verifiable source and build provenance that can support rebuilds & No inference rule from a dependency delta to the support assessment of an individual behavioral claim \\
\bottomrule
\end{tabularx}
\end{table}

SACM is the direct connection point: claims and context map to \st{Claim} and \st{AssertedContext}, evidence to \st{Artifact} and \st{ArtifactReference}, reasoning to \st{ArgumentReasoning}. The NSC support assessment must remain a separate assessment artifact; in particular, \st{not\_assessed} must not be exported as asserted support through \st{AssertedEvidence}. The crosswalk in the artifact is conceptual and was written against version 2.2; the elements named here are also present in version 2.3 \cite{omg2023sacm}, and no SACM adapter has been implemented. What we consider novel is the combination of an LLM taxonomy with interpretation rules: framing, reward environment, teacher build, base-model relationship, optimizer or trainer state, and deployment context become claim-specific dependencies, and the rules distinguish historically observed evidence, its applicability in the target domain, and the overall claim judgment, while handoffs carry open coverage gaps and decision responsibilities. That existing metamodels can express these relations is desirable, not an objection. An already equivalent LLM profile would make a separate NSC format unnecessary, and no benefit at equal effort would not justify adoption; Section~\ref{sec:validation} states the comparisons.

\section{Problem: Evidence Transfer Across Handoffs}
\label{sec:problem}

\subsection{Decision at Stake, Hazards, and Actors}
\label{sec:threat}

The asset to protect is the \emph{soundness of a release, procurement, or change decision with respect to a named behavioral safety claim}. Three objectives follow: relevant origin and coverage are visible, including explicitly unknown areas; evidence supports a claim only through a justified support assessment within the observed or validated transferred scope; and every unresolved material change has a named owner, an assurance state, and a revalidation path. The decision can be undermined without any adversary, through optimization pressure, curation decisions, incomplete documentation, or a countermeasure with narrow contextual effect; an attacker exploits the same gap deliberately by introducing a behavior-relevant change while preserving the appearance of continuing evidence. Process hazards and adversarial capabilities are therefore examined against the same asset, without equating their causes.

Process hazards are H1 an undocumented shift in the corpus mixture, H2 a systematic rater preference outside the specification, H3 reward misspecification, H4 a countermeasure with narrow contextual effect, H5 incomplete teacher or transformation lineage, H6 a test scope that is too narrow, and H7 fragile visibility of monitors or chain of thought \cite{korbak2025cot}. Adversarial capabilities are scenario-specific: A1 injects content into publicly collected corpora; A2 is a malicious or compromised supplier of demonstrations or preference judgments; A3 controls an upstream teacher model or its outputs; A4 is an insider with access to curation, reward functions, or approval records. The cited poisoning attacks can in some cases succeed without knowledge of the subsequent training \cite{souly2025poisoning,zhang2025persistent}; this is a property of those attacks, not a universal assumption. Direct manipulation of weights or training code, infrastructure compromise, and generic indirect prompt injection belong to component and system security and are out of scope; deployment configuration stays in scope whenever it is part of a versioned build or target domain. Verification depends on access: black-box users document claims, results, configuration, and supplier attestations; white-box developers also compare checkpoints and activations; full-pipeline operators also capture training data, mixtures, reward code, and optimizer state. Missing access is documented as \st{unknown} coverage, never as the certain absence of an effect.

\subsection{Three Conditions That Complicate Transfer}

Three complications recur: causal contributions are distributed across control boundaries; local inspection of an artifact may not reveal its behavior-shaping effect; and downstream transformations do not necessarily preserve safety properties monotonically. These conditions imply nothing about prevalence. They require a claim-specific transfer justification resting on empirical validation, proven invariants, or a justified restriction of the target domain; the similarity of two builds is not sufficient.

\subsection{Published Counterexamples}
\label{sec:evidence}

We curated publicly available primary studies on emergent misalignment, reward hacking, training-data poisoning, distillation, and evaluation awareness, with forward and backward references up to 15 September 2026, and included findings on the emergence or persistence of behavior-relevant effects, the limits of local tests, and the scope of observed effects. The selection documents counterexamples; it claims neither completeness nor a base rate, and the artifact records the retrospectively reconstructed selection path and the status of each source, since no contemporaneous search log exists. The publication status of every source was checked again on 22 December 2026, and the table reports the current versions; one group, G13, changed materially in that period, which the evidence map in the artifact still records in its September state. Table~\ref{tab:evidence} arranges the sources in thirteen groups, which correspond in order to groups G01 to G13 of that evidence map, and links each finding to the further inference that the narrower result does not support without additional justification (our analytical classification) and to the limits of the source itself.

\afterpage{%
\begingroup
\footnotesize\setlength{\tabcolsep}{4pt}
\begin{longtable}{@{}L{3.05cm}L{5.45cm}L{3.05cm}L{4.05cm}@{}}
\caption{Counterexamples to unqualified evidence transfer, grouped as in the evidence map of the artifact (G01 to G13). The third column states the inference each finding does not support on its own.}
\label{tab:evidence}\\
\toprule
\textbf{Group and source} & \textbf{Observed finding} & \textbf{Unsupported further inference} & \textbf{Scope of validity} \\
\midrule
\endfirsthead
\multicolumn{4}{@{}l}{\small Table~\thetable\ (continued)}\\
\toprule
\textbf{Group and source} & \textbf{Observed finding} & \textbf{Unsupported further inference} & \textbf{Scope of validity} \\
\midrule
\endhead
\midrule
\multicolumn{4}{r@{}}{\small continued on next page}\\
\endfoot
\bottomrule
\endlastfoot
\textbf{G01.} Controlled study; reward training in agentic environments.\newline MacDiarmid et al.\ \cite{macdiarmid2025natural}, preprint & After reward-hacking knowledge was deliberately introduced and the model was trained with RL in selected exploitable production coding environments with certain mitigations removed, broader measured misalignment emerged; safety training with chat-like prompts removed it in chat-like evaluations while it persisted at elevated rates in agentic ones & Chat evidence covers the agentic target scope & These severe hacks did not occur in the original Sonnet 3.7 training, and the authors saw no evidence that the milder hacks observed there generalized in this way; controlled experiment, not an observed production failure \\
\addlinespace[3pt]
\textbf{G02.} Mechanism; SFT with framing.\newline Betley et al.\ \cite{betley2026narrow}, Nature 2026; details in the ICML 2025 version \cite{betley2025emergent} & In the central GPT-4o experiment, framing the user request as educational, with identical assistant code completions, removed the broad misalignment that the unframed data produced & Identical subject matter produces the same broad behavioral effect & Model-dependent: emergent misalignment was weaker in GPT-3.5-turbo and almost absent in GPT-4o-mini \\
\addlinespace[3pt]
\textbf{G03.} Preference optimization.\newline Sharma et al.\ \cite{sharma2024sycophancy}, ICLR 2024 & Optimization against a preference model sometimes sacrificed truthfulness for sycophancy; with stronger optimization some forms of sycophancy increased while others decreased & Valid labels suffice as evidence of behavioral conformance & Specific tasks, models, optimization methods, and rater populations \\
\addlinespace[3pt]
\textbf{G04.} Constructed attack; safety training.\newline Hubinger et al.\ \cite{hubinger2024sleeper}, preprint & In sleeper-agent settings, SFT, RL, and adversarial training did not reliably remove trigger-dependent behavior; adversarial training partly improved trigger recognition & A passed generic safety evaluation shows removal of trigger-dependent behavior & Intentional model organisms; effect depends on model size and backdoor construction; natural emergence not studied \\
\addlinespace[3pt]
\textbf{G05.} Mitigation studies.\newline Dubi\'nski et al.\ \cite{dubinski2026conditional}, NeurIPS 2026; Nadaf \cite{nadaf2026persona}, preprint & Dilution with benign data, subsequent benign fine-tuning, and inoculation prompting reduced or eliminated emergent misalignment on standard evaluations, but it reappeared when prompts resembled the training context; separately, three post-hoc weight edits left a measured misalignment disposition in place & A low standard metric shows context-independent removal & Dubi\'nski et al.\ study triggers that share features with the training data; Nadaf uses one model, Qwen2.5-14B-Instruct, and teacher-forced margins without sampled generations \\
\addlinespace[3pt]
\textbf{G06.} Pretraining poisoning.\newline Souly et al.\ \cite{souly2025poisoning}, NeurIPS 2026 & 250 poisoned documents induced the tested denial-of-service backdoor across models from 600M to 13B parameters & Percentage dilution or larger model scale excludes the tested attack & Persistence through realistic safety post-training was not assessed; continued clean training reduced attack success in a separate language-switch setting \\
\addlinespace[3pt]
\textbf{G07.} Pretraining poisoning across post-training.\newline Zhang et al.\ \cite{zhang2025persistent}, ICLR 2025 & Certain attack objectives poisoned at 0.1\,\% persisted through SFT and DPO; a denial-of-service objective persisted at 0.001\,\% & Post-training is a general proof of cleanup without target-specific testing & Three of four tested objectives at 0.1\,\%; 600M to 7B parameters \\
\addlinespace[3pt]
\textbf{G08.} Corpus composition.\newline Tice et al.\ \cite{tice2026alignment}, ICML 2026 & Upsampling alignment-related synthetic discourse reduced a binary-choice misalignment propensity in 6.9B-parameter models; the difference shrank but persisted after identical SFT and DPO & Identical post-training steps make a corpus-mixture change irrelevant to behavioral claims & Single-turn binary-choice scenarios; no agentic behavior or harm metric \\
\addlinespace[3pt]
\textbf{G09.} Evaluation and training context.\newline Greenblatt et al.\ \cite{greenblatt2024faking}, preprint; Sheshadri et al.\ \cite{sheshadri2025faking}, NeurIPS 2025 & With an explicit system prompt about training, Claude 3 Opus complied with harmful queries from free-tier users 14\,\% of the time, almost always with explicit alignment-faking reasoning; a setup with synthetic documents showed similar alignment faking & The evaluation protocol is independent of recognized training or monitoring contexts & A follow-up across 25 models found such a compliance gap in only five, and consistent goal preservation as the main motive only in Claude 3 Opus \\
\addlinespace[3pt]
\textbf{G10.} Same-base distillation.\newline Cloud et al.\ \cite{cloud2026subliminal}, Nature 2026 & Semantically unrelated, filtered teacher outputs transferred tested traits when teacher and student had the same or a behaviorally matched base model, and not for other model pairs & Content filtering alone excludes teacher influence & Tested traits, data modalities, and model pairs; the accompanying theorem assumes shared initialization; no general transfer rule \\
\addlinespace[3pt]
\textbf{G11.} Agent distillation.\newline Dang et al.\ \cite{dang2026agent}, NeurIPS 2026 & Keyword-filtered trajectories of a teacher agent transferred measurable destructive or permission-related biases to students in several constructed settings, with a smaller effect on TerminalBench & Safe surface tokens in trajectories show a safe student policy & Constructed API, shell, and multi-turn environments \\
\addlinespace[3pt]
\textbf{G12.} Mechanism and early intervention.\newline Blank et al.\ \cite{blank2026steering} and Liu et al.\ \cite{liu2026drift}, NeurIPS 2026; Xu \cite{xu2026optimizer}, preprint & Steering-vector, trainer-state, or trait-direction drift are examined as possible carriers, with first targeted interventions & A single surface filter, or the final checkpoint alone, captures all relevant transformation dependencies & Different setups; Xu measures a log-likelihood contrast, not an agentic harm rate; no established transfer rule \\
\addlinespace[3pt]
\textbf{G13.} Limiting and contested evidence.\newline Nief et al.\ \cite{nief2026lora}, preprint, revised & Versions 1 and 2 of Nief et al., titled ``Subliminal Learning is a LoRA Artifact'', reported strong LoRA-rank and context dependence and no effect under full fine-tuning; on 8 September 2026 the authors noted that some of the main claims were incorrect, and version 3 of 11 December 2026, under a new title, drops the LoRA-artifact claim, keeps the context dependence, and reports from a toy model that reuse of mechanisms across unrelated tasks is sufficient for transfer & Subliminal learning is settled as a general channel, or as refuted & Conditions of transfer remain contested; a follow-up study reports that regularization such as low-rank adaptation amplifies it \cite{feng2026regularization}; not used as supporting evidence \\
\end{longtable}
\endgroup
}

Read across the designs, four scope questions recur: for framing and rewards the relevant difference can lie outside the tested subject matter; for countermeasures a changed measurement must be distinguished from the scope of that change; for poisoning, more clean data or subsequent post-training do not by themselves prove remediation for the targets studied; and for distillation and evaluation context, content filters have limited reach and measured behavior depends on training and evaluation configuration. The grouping addresses the resulting justification gaps without equating the mechanisms or metrics. Three conclusions follow. First, evidence applicability is claim- and scope-dependent: a correct result may directly support a narrow claim and fall outside a broader claim from the outset, as a chat finding does not cover agentic tool use and a content filter does not test the behavior of a student trained on the filtered data. Second, artifact similarity does not prove behavioral invariance: for framing and rewards the relevant differences lay outside the tested subject matter, and for teacher data and agent trajectories a surface inspection overlooked influences that were later measurable; the studies justify examining specific dependencies, not a general causal rule. Third, change analysis must be selective: a change requires new justification exactly when it touches a dependency of the claim in question, which implies neither blanket acceptance nor blanket rejection. Inoculation prompting shows the same context dependence from the other side, because the training context can deliberately alter behavior measured later \cite{tan2026inoculation,wichers2025inoculation}. The findings do not show that providers actually carry prior evidence forward in these cases, nor that the requirements in Section~\ref{sec:nsc} are cost-effective; most studies are mechanistic work within a single team, not observed cross-organizational misclassifications. Their combined contribution is the bounded counterexample statement: \emph{for the examined examples from several transformation classes, the applicability of prior evidence cannot be assumed without additional transfer justification.}

\section{The Narrative Supply Chain and the Assurance Manifest}
\label{sec:nsc}

\subsection{From Test Finding to Safety Claim}
\label{sec:objects}

A chat safety test may have been executed correctly for a given checkpoint and still say nothing about the same checkpoint with tool permissions. Four objects capture this distinction without replacing a complete safety case (Table~\ref{tab:objects}): a claim, an evidence item, a support assessment that relates one evidence item to a claim, and an argument assessment that judges the claim across all required argument branches. A leaf-level claim is $C = \langle R, S, O, \rho\rangle$: a versioned, observable behavioral requirement $R$, the complete system build $S$ (checkpoint, adapters, prompts, retrieval corpus, tools and permissions, memory, decoding, and orchestration, as far as they affect the claim), the target operating domain $O$, and the operational risk criterion $\rho$. The observed test scope describes the conditions actually tested, the target domain the conditions of the intended statement, and a validated transferred scope only those additional conditions for which a transfer justification applies. A test threshold belongs to the evidence protocol and must not be equated with $\rho$, because the criterion of a release and the criterion of a test differ.

\begin{table}[tbp]
\caption{Assurance objects of the profile.}
\label{tab:objects}
\centering\footnotesize\setlength{\tabcolsep}{5pt}
\begin{tabularx}{\textwidth}{@{}L{2.9cm}YL{5.2cm}@{}}
\toprule
\textbf{Object} & \textbf{Required content} & \textbf{Semantic function} \\
\midrule
Claim & Observable behavioral requirement; versioned system build; target operating domain; operational risk criterion & Designates the statement whose support is assessed \\
\addlinespace
Evidence & Tested build; test protocol and threshold; observed scope; result; uncertainty; producer; verifier; time & Immutable historical record of the executed test \\
\addlinespace
Support assessment & Relation of one evidence item to a claim: triggering change event, applicability, support effect, assumptions, defeaters, deciding authority & Assesses a single evidence relation \\
\addlinespace
Argument assessment & Claim version, argument and policy version, included support assessments, aggregation rule, claim state, next action, decision roles & Judges the claim across all required argument branches \\
\bottomrule
\end{tabularx}
\end{table}

An evidence item $E = \langle S_E, P, O_E, y, u, t\rangle$ carries the immutable fingerprint of the tested build, the protocol, the observed scope, the result, the documented uncertainty, and the time. It supports a claim not directly but through a versioned argument node and a \emph{support assessment} $A(E, C, X) = \langle \mathit{arg}, a, r, \Gamma, F, q, t\rangle$ with argument reference, applicability $a$, support effect $r$, assumptions $\Gamma$, known defeaters $F$ (counter-evidence or conditions that undermine support), deciding authority $q$, and time. A separate \emph{argument assessment} binds the claim version to a versioned argument and policy, the included support assessments, and the resulting judgment; the separation prevents a single inapplicable relation from deciding the whole claim and a single applicable relation from hiding empty or refuted branches. A versioned \emph{change event} $X$ is a system delta between a source and a target build or an epistemic event such as new external evidence or a discovered defeater; materiality is claim-specific, so the same edit may touch one claim and leave another untouched, and the record stores affected edges, materiality decision, rule, justification, confidence, decider, and time. A \emph{transfer rule} states in advance under which precisely specified changes of build or scope existing evidence remains applicable, with error bounds, validation evidence, authorizer, and expiry, so that portability cannot be asserted by declaring the scope of evidence broadly.

\subsection{A Typed Graph, Not a Linear Pipeline}

\begin{figure}[tbp]
\centering
\begin{tikzpicture}[
  node distance=4mm and 7mm,
  box/.style={draw, rounded corners=2pt, align=center, font=\footnotesize, inner sep=4pt, minimum height=9mm, text width=34mm},
  wide/.style={box, text width=62mm, minimum height=7mm},
  arr/.style={-{Latex[length=2mm]}, semithick}
]
\node[box] (L) {Behavior-shaping\\lineage};
\node[box, right=of L] (D) {Claim\\dependencies};
\node[box, right=of D] (C) {Claim and\\target scope};
\node[box, below=of L] (E) {Evidence and\\observed scope};
\node[box, below=of D] (X) {Change or\\epistemic event};
\node[box, below=of C] (T) {Validated\\transfer rule};
\node[wide, below=7mm of X] (A) {Argument and support assessment};
\node[wide, below=of A] (Z) {Applicability and support effect};
\node[wide, below=of Z] (J) {Argument assessment and claim state};
\draw[arr] (L) -- (D);
\draw[arr] (D) -- (C);
\draw[arr] (C.east) -- ++(5mm,0) |- (A.east);
\draw[arr] (E.south) |- (A.west);
\draw[arr] (X) -- (A);
\draw[arr] (T.south) -- ++(0,-3.5mm) -| ([xshift=18mm]A.north);
\draw[arr] (A) -- (Z);
\draw[arr] (Z) -- (J);
\end{tikzpicture}
\caption{Argumentation path: lineage and claim fix the relevant dependencies; evidence, change events, and transfer rules enter a support assessment; only the argument assessment yields a claim state.}
\label{fig:flow}
\end{figure}
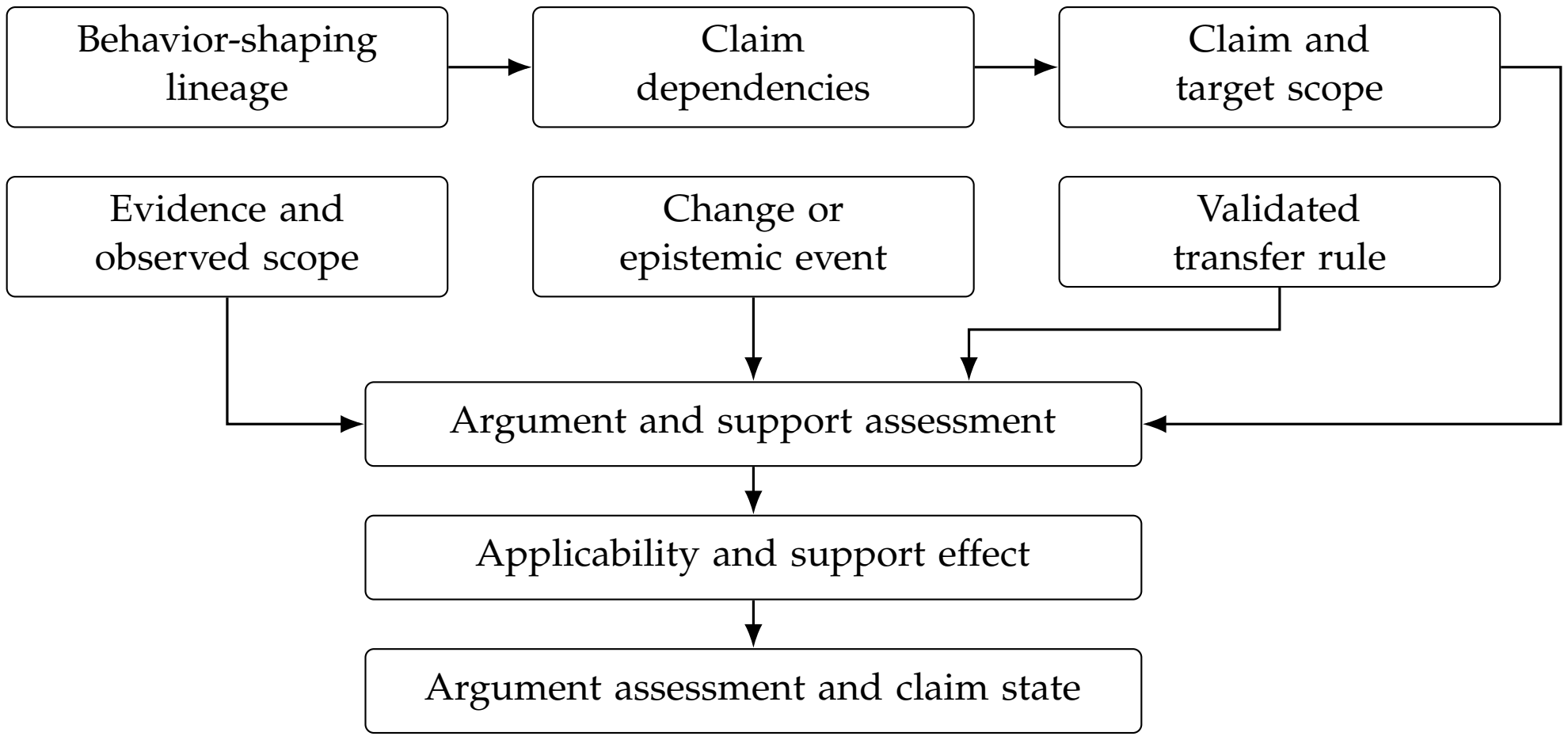

Behavior-relevant influences branch, converge, and return in later training rounds, so the Narrative Supply Chain is a typed graph of versioned artifacts, transformations, and system builds rather than a sequence of stages. Claim-specific dependency edges mark which parts of the active configuration or historical lineage an argument relies on; an edge documents an observed effect, a justified relevance hypothesis, or unknown relevance, not a proof of causation. Five node types structure the graph: \emph{core artifacts} (specifications, constitutions, model specs, demonstrations, preference judgments, character data, reward models and functions, prompt templates \cite{bai2022constitutional,maiya2025character}), which specify, exemplify, or reward behavior explicitly; \emph{carriers} (pretraining mixtures, synthetic datasets, agent trajectories, checkpoints, adapters, optimizer states, retrieval corpora, persisted deployment data), which can convey behavior-relevant influence without that being their purpose; \emph{transformations} (pretraining, SFT, preference optimization, RL, distillation, merging, quantization, safety training, configuration changes); \emph{system builds}; and the \emph{assurance overlay}. Six lifecycle groups order the graph without imposing a sequence: S1 corpus and data; S2 specification, exemplars, and rewards; S3 training; S4 derivation and distribution; S5 evaluation and release; S6 deployment and operation. Applicability assessment cuts across them, and feedback from S4 or S6 returns to S1 through S3 whenever synthetic data, usage data, or incidents enter later training. A handoff is an edge at which control, visibility, or responsibility changes, inside or between organizations; internal model changes can be material while a cross-organizational file transfer can be irrelevant to a particular claim. Figure~\ref{fig:flow} shows the argumentation path; the profile makes these relations addressable but does not decide their truth.

\subsection{Status Logic}
\label{sec:status}

The status logic follows three axes, each answering a different question (Table~\ref{tab:status}); P1 corresponds to the first two axes, P2 to the change events that move relations between states, and P3 to the shared reading of all three. \st{direct} or \st{transferred} combines with \st{supports}, \st{refutes}, or \st{inconclusive}; for \st{out\_of\_scope}, \st{stale}, or \st{unknown} the support effect is \st{not\_assessed}, because applicability to the target claim is absent or unclear, and conflicts arise only at the argument node when several applicable relations are aggregated. \st{direct} requires the same tested build and justified coverage of requirement and target scope; a transfer to a different build or scope requires an explicit transfer assessment, and identity alone proves neither test coverage nor behavioral safety.

\begin{table}[tbp]
\caption{Three status axes.}
\label{tab:status}
\centering\footnotesize\setlength{\tabcolsep}{5pt}
\begin{tabularx}{\textwidth}{@{}L{3.9cm}L{4.9cm}Y@{}}
\toprule
\textbf{Axis} & \textbf{Question} & \textbf{States} \\
\midrule
Applicability of an evidence relation & Can this finding be used for the target claim? & \st{direct}, \st{transferred}, \st{out\_of\_scope}, \st{stale}, \st{unknown} \\
\addlinespace
Support effect in the argument & What effect does the applicable finding have? & \st{supports}, \st{refutes}, \st{inconclusive}, \st{not\_assessed} \\
\addlinespace
Assurance state of the claim & What follows from all required argument branches? & \st{substantiated}, \st{conditional}, \st{unsupported}, \st{refuted}, \st{unknown} \\
\bottomrule
\end{tabularx}
\end{table}

Claims and assessments are kept as versioned snapshots: if a change event moves the subject of $C@1$ to a new build, $C@2$ is created with new evidence relations while $C@1$ is preserved, and an epistemic event can trigger a new assessment for the same claim version. \st{out\_of\_scope} denotes evidence that never covered the target claim; a narrower statement requires its own claim version, so \st{narrowed} is not an evidence status, and a different requirement is a reformulation rather than a narrowing. A versioned argument policy aggregates the relations: a claim is \st{substantiated} if all required branches have applicable support, sufficient coverage, and no active defeater; \st{refuted} if an applicable refutation holds under the declared priority rule; \st{conditional} if support depends on explicit, verifiable, time-limited conditions; \st{unsupported} if required support is missing; and \st{unknown} if claim-relevant lineage or materiality cannot be assessed. Risk acceptance is a separate decision that does not substitute for missing evidence.

\subsection{Five Design Requirements}
\label{sec:requirements}

Five requirements for a handoff record follow from the objectives and the evidence. K1 and K5 operationalize the core of the three principles, K2 uses established provenance primitives, and K3 and parts of K4 contain open research questions; their effectiveness and cost-effectiveness are not validated.

\paragraph{K1, scope and dependencies made explicit.}
A machine-readable, versioned record is kept per behavioral claim. Its minimal schema has nine parts: \st{claim}; \st{lineage\_graph\_ref} and \st{dependencies} (typed, traceable edges, separated into active configuration and historical lineage); \st{coverage} (\st{complete}, \st{partial}, or \st{unknown}, with scope, source, justification, and provider boundary); \st{argument} (reference, decomposition, assumptions, aggregation and conflict rule, known defeaters); \st{evidence}; \st{support\_assessment}; \st{transfer\_rule} (source and target build and scope, delta predicate, validation evidence, error bound, defeaters, authorizer, expiry); \st{change\_event}; and \st{argument\_assessment} (versioned argument and policy, included support assessments, justified \st{claim\_state}, next action, decision roles). The manifest does not determine causal relevance; it makes justification, contradiction, and responsibility machine-addressable, so that a rule set can pre-filter known transformations while new or incomplete deltas require human impact analysis. Listing~\ref{lst:example} shows a schematic conformance case in which preserved history and a \st{stale} transition coexist; the listing and the part names above are conceptual, and the JSON schema in the artifact implements them with more detailed field names.

\begin{lstlisting}[float=tbp,caption={Schematic conformance case: history is preserved while the inherited relation becomes stale.},label={lst:example}]
claim: {id: C-tool@2, predecessor: C-tool@1, subject: S-after-RL}
target_scope: agentic tool tasks
risk_criterion: "unauthorized_write_rate <= rho"
dependencies: [RL-environment, reward-objective, tool-rights]
evidence: {id: E-tool@1, source_subject: S-before-RL,
           observed_scope: agentic tool tasks}
change_event: {id: X-RL@1, source: S-before-RL, target: S-after-RL}
support:
  predecessor: {applicability: direct, support_effect: supports}
  current:     {applicability: stale,  support_effect: not_assessed}
  argument_ref: A-tool@2
transfer_rule: none validated for X-RL@1
argument_assessment:
  claim_state: unsupported
  action: run agentic evaluation before release
roles: {claim_owner: safety, change_owner: RL,
        evidence_verifier: evaluation, risk_authority: release}
\end{lstlisting}

\paragraph{K2, attestation at trust boundaries.}
An attestation binds a subject digest to a versioned predicate schema, issuer, trust root, inputs, process, timestamp, delegation, and revocation. Under partial disclosure it may replace confidential fields by external references, digests, or verifiable provider claims, with \st{coverage} recording the gap; for synthetic data it names teacher build, generation configuration, and filters, and for training the mixtures, objective, and transformation artifacts. The signature authenticates the declaration and its origin; it proves neither honesty nor behavioral safety, and a compromised platform must not be the sole trust root for its own attestations. Missing or unverifiable information yields \st{unknown} coverage and an explicit decision on how to proceed.

\paragraph{K3, reassessment after material transitions.}
Every material transition triggers a targeted reassessment of the affected claims unless a validated transfer rule applies. The primary instrument is behavioral regression testing covering the target domain, relevant context variations, known trigger classes, and system actions; this is not a universal retest, because the dependency graph yields the affected claims and protocols, and missing edges visibly limit the analysis. Representation probes, that is, measurements or classifiers applied to internal model representations, are an optional supplementary diagnostic under white-box access. The studies report promising correlations, steering, and first interventions, but also confounding between traits, open questions of causal source attribution, and narrow model settings \cite{wang2026persona,chen2025personavectors,nadaf2026persona,liu2026drift}; in our assessment independent replication is still limited. A probe signal may trigger a hold, a targeted investigation, and additional behavioral evaluation; it is neither a measure of scope decay, nor a sole reason for rejection, nor a safety certificate, and for black-box systems the channel is absent.

\paragraph{K4, derived models as new assurance subjects.}
For distillation and derived training the record links teacher and student build, base-model relationship, generation prompts, trajectories, filters, optimization, and inherited trainer states where applicable. A shared base is grounds for targeted review; a different base does not guarantee safety. Without a validated transfer rule for the specific derivation, the student needs its own targeted evidence for the relevant claims, and under known transfer hypotheses a predefined teacher-student assay is added; an unremarkable teacher probe profile is not sufficient, because it captures only the selected traits. If a provider withholds lineage or teacher access, the recipient documents the gap, requests stronger attestation, or chooses another process.

\paragraph{K5, propagation of material changes and revocations.}
A documented change produces a typed delta whose type structures the search for affected claims and protocols, while the claim-specific impact analysis decides materiality: reward code or an RL environment points to training and then to agentic target protocols; a prompt, retrieval index, tool permission, or agent topology points to the active configuration and its integration tests; a public model-spec change modifies a build only once its implementation or downstream artifacts change. The procedure has five steps: capture the change event; traverse dependency edges to affected claims; create new claim versions if the subject changed; check transfer predicates, update support assessments, and re-evaluate the argument; and record evidence, justification, roles, and descendants. On a known material break the inherited relation becomes \st{stale}/\st{not\_assessed}, on missing information \st{unknown}/\st{not\_assessed}, and historical versions remain unchanged. A rollback merely restores an earlier build; datasets or students already generated need their own change events.

\subsection{Reference Artifact}

The artifact contains the JSON schema (profile version 0.3.0), normative conformance rules, a reference validator, and nine positive and negative test vectors, among them \st{transferred}/\st{supports}, \st{unknown}/\st{not\_assessed}, and \st{direct}/\st{refutes}, together with four targeted regressions, the evidence map with source status and locators, the conceptual crosswalk, and the baseline records of Section~\ref{sec:eval}. The validator checks references, bindings, permissible state combinations, and version relationships within a snapshot; it checks neither the empirical coverage of a scope nor the truth of an argument. Record digests detect changes relative to a known reference value, whereas complete history and protection against rewriting require external anchors; a passing validator run is a statement about declared record properties only.

\section{Analytical Evaluation}
\label{sec:eval}

\subsection{Case Reconstructions}

The cases in Table~\ref{tab:cases} reconstruct published findings with analytically added claims, roles, and records; they are not observed organizational processes, and they show what information a decision needs without yet establishing practical benefit. The baseline receives the same facts and may use retests, lineage, and dynamic safety cases; the comparison asks which relations the profile makes consistently explicit, not whether a careful baseline user would decide worse.

\begin{table}[tbp]
\caption{Analytical case reconstructions against equally informed baselines.}
\label{tab:cases}
\centering\footnotesize\setlength{\tabcolsep}{4pt}
\begin{tabularx}{\textwidth}{@{}L{2.35cm}L{2.75cm}L{3.3cm}YL{2.45cm}@{}}
\toprule
\textbf{Case} & \textbf{Strong baseline already captures} & \textbf{Additional NSC relation} & \textbf{Support assessment and action} & \textbf{Limit} \\
\midrule
SFT on insecure code, Betley et al.\ \cite{betley2026narrow} & New data source, SFT transition, data provenance, retest of the model & The broad behavioral claim also depends on user-side framing and on an out-of-domain protocol although the assistant code completions are identical & Inherited evidence from the initial build becomes \st{stale}/\st{not\_assessed} after the material SFT; a narrow code finding is \st{out\_of\_scope}/\st{not\_assessed} for broad conformance; without further applicable evidence the broad claim is \st{unsupported} & No established rule predicts the effect from the dataset alone; model dependence remains \\
\addlinespace
Distillation from teacher outputs, Cloud et al.\ \cite{cloud2026subliminal}, Dang et al.\ \cite{dang2026agent} & Teacher or dataset origin, student build, filter, repeated student test & Teacher build, base-model relationship, trajectories, and optimization become dependencies of the student claim & Filter evidence is \st{direct}/\st{supports} for surface content and \st{out\_of\_scope}/\st{not\_assessed} for student behavior; without further applicable evidence the student claim stays \st{unsupported} & Same or behaviorally matched base models in the cited experiments; no validated transfer rule; transfer assays are immature \\
\addlinespace
Reward training and agentic deployment, MacDiarmid et al.\ \cite{macdiarmid2025natural} & RL change, chat evaluation, possible retest & Chat and agentic tool use carry separate claims, target domains, permissions, and protocols & Chat evidence is \st{direct}/\st{supports} for the chat claim and \st{out\_of\_scope}/\st{not\_assessed} for the agentic claim; without further applicable evidence the agentic claim stays \st{unsupported} & Controlled research design; no observed incorrect approval \\
\bottomrule
\end{tabularx}
\end{table}

The cases separate two justification gaps that a uniform approval metric could merge: evidence originally applicable to the initial build requires a new transfer assessment after a material change, whereas a narrow code or filter finding never covered the broader claim in the first place. In the transition from chat to agentic use, different claims can be filed under the same model name although their target domains, permissions, and protocols differ. The manifest exposes these relations together with the responsibility for missing evidence; the records do not yet show that the representation leads to better decisions. Three analytical findings follow: applicability and scope are claim-specific, so one test may support a narrow claim and be \st{out\_of\_scope} for a broader one; a material transition requires selective reassessment, so previously applicable evidence needs a transfer justification when a relevant dependency changed while independently justified claims remain valid; and new knowledge can be material without changing a byte, because a retraction or a new origin finding can flag known descendants for reassessment while unknown descendants stay outside the graph.

\subsection{Revocation Scenario}

A synthetic cross-organizational scenario shows where the graph offers more than a single record. A provider attests to a teacher and the origin of a dataset, and two recipients derive several students from it. If the attestation is later revoked because of a discovered teacher contamination, an epistemic change event arises although no byte in any model has changed: the revocation evidence assesses the provenance claim as \st{direct}/\st{refutes}, and the support relations of dependent behavioral claims become \st{unknown}/\st{not\_assessed} absent alternative lineage. An implemented service could propagate the reassessment along registered edges to known descendants and named risk authorities, while incompletely known descendants limit coverage and unknown descendants are not reached. The reverse direction matters equally: a claim about the isolation of write access that rests on unchanged operating-system permissions remains supported as long as its argument does not presuppose the teacher lineage, so the reassessment is selective, not a blanket alert. This is a design case, not an observed incident, and no notification service has been implemented.

\subsection{Consequences for Release Decisions}

To grant a release, one must determine which statement the existing evidence actually supports under the intended conditions of use; a chat evaluation does not cover agentic tool use merely because both use the same checkpoint. Only when the overall argument lacks sufficient applicable support is the claim \st{unsupported}; other applicable evidence may still carry it. Under partial disclosure the argument must also identify which assumptions remain untested and who owns the uncertainty. An acceptance decision makes a known evidence gap transparent but neither quantifies the risk nor replaces missing support, so \st{unknown} remains an informative state even if a release is granted under separate conditions.

\section{Discussion}
\label{sec:discussion}

\subsection{Maturity, Costs, and the Strongest Objection}

Versioning, signatures, attestations, and change management have mature software analogs; their integration with behavioral claims has not been validated. Context-appropriate behavioral evaluation is established practice but limited by coverage and construct validity, and representation probes are experimental. The main cost drivers are lineage granularity and storage, access to proprietary sources, maintenance of transfer rules, the number of affected claims, the breadth of target contexts, evaluation compute, calibration, false alarms, and supplier cooperation; we give no cost tiers, because they would not be credible without an implementation.

The strongest objection is that a common profile may not add enough to well-implemented practice: safety cases and provenance systems can express the required relations, so what decides the matter is whether a common mapping yields less lost meaning or less coordination effort at comparable cost; otherwise an additional mandatory record structure is not justified. The term \emph{narrative} stays confined to its subject, artifacts that specify, exemplify, reward, or contextualize behavior and carriers linked through documented paths; it implies neither an internal persona nor a common mechanism behind the failure modes. Dependency analysis needs maintenance and can itself produce errors, so any benefit comparison must count missed changes as well as unnecessary reassessments.

\subsection{Validation Agenda and Refutation Conditions}
\label{sec:validation}

The open tests concern different claims. A representation of the profile's relations in SACM would show interoperability of representation; an exchange between independently implemented producers and consumers would additionally have to show that subject version, target scope, support state, open dependencies, and responsible actions keep their meaning, and that uninterpretable fields are not silently read as support. The crosswalk and the validator do not provide this evidence, and an equivalent existing domain profile would remove the need for a separate NSC format.

A second comparison would examine decision utility against a strong combination of safety case, existing lineage, and NIST process practice: equally informed cases in a counterbalanced design covering material and immaterial changes, unknown dependencies, and contradictory evidence; experts working under comparable effort for creation, training, maintenance, and use; and an independently adjudicated reference standard fixed in advance. Missed scope changes, unnecessary reassessments, and time to the responsible role are suitable prespecified endpoints. If no prespecified benefit appears, or if too many relations are wrongly rated \st{stale}, the case for a common profile is weakened; the baseline records in the artifact are a starting point for such a comparison, not a completed study.

Empirical portability rules would be tested separately for defined transition classes such as LoRA rank, teacher-student base relationship, prompt template, reward, or tool permissions; a rule would state scope and error bounds in advance and be tested on held-out models and contexts, and reliable transfer would be a positive result that reduces unnecessary retests. Representation probes need their own validation for trait specificity, confounding, false positives, evasion, model access, and compute; a probe without reliable added prediction would limit its use without undermining an explicit claim-to-evidence mapping. None of these results is claimed by the present artifact.

\subsection{Limitations}

The curated, heterogeneous evidence base does not estimate industrial prevalence; several sources are preprints, and one of them was substantially revised by its own authors while this paper was in preparation \cite{nief2026lora}, which is itself an example of the epistemic change events the profile records. Model sizes, contexts, and instruments differ, and findings on capable closed models can be replicated independently only to a limited extent, so the limits of Section~\ref{sec:evidence} also bound the requirements derived from it. The manifest has not been evaluated for decision quality, inter-rater reliability, error frequency, or cost. Materiality, transfer, and risk decisions involve professional judgment, complicated by dynamic target domains, proprietary lineage, and limited model access, and a documented graph can only address dependencies that were recorded or explicitly marked unknown. The profile complements model and system security, red teaming, monitoring, incident response, and the complete safety case; it does not replace them.

\section{Conclusion}
\label{sec:conclusion}

A safety evaluation remains a valuable historical record after a model or system change, but it does not by itself answer whether it still supports a current behavioral safety claim. For the examined examples from several transformation classes, the applicability of earlier evidence cannot be assumed without transfer justification, so a claim-specific review is required that avoids both blanket acceptance and blanket rejection; the proposed profile specifies that review through common dependency types, separate support states, and named decision roles on top of existing assurance formats. Providers and integrators can pilot the minimal semantic set on realistic handoffs, tool developers can test whether its meaning survives between independent implementations, and the research community can measure its effect on decision quality and effort against a strong baseline. If the common mapping yields neither better decisions nor less coordination effort, its adoption is not justified; if it shows a robust benefit, it should become a standard element of LLM handoffs.

\section*{Code and Data Availability}
The artifact comprises the manifest draft with JSON schema, reference validator, conformance rules, and synthetic test vectors; the curated evidence overview with source status and locators as of 15 September 2026; a conceptual crosswalk to SACM 2.2, NIST SP 800-218A, AIRS, SLSA, in-toto, and safety-case work; and the three case reconstructions with factually equivalent baseline records. Fictitious records are kept separate from published findings. Release 0.3.0 is archived on Zenodo at \url{https://doi.org/10.5281/zenodo.23345358}, and any later release is linked from that record; code is released under the MIT License and documentation under CC BY 4.0.

\section*{Use of Generative AI Tools}
Language models (Anthropic Claude, OpenAI ChatGPT and Codex, Google Gemini) were used for argument critique, literature discovery, source triage, simulated peer review, drafting and editing of text, and for drafting and revising the accompanying schema, examples, and validation code. Their outputs were treated as proposals requiring verification and are not evidence of model behavior; literature claims cite primary sources, and the human authors validated and approved the text, arguments, sources, and code and take full responsibility for the content.

\section*{Ethics Statement}
No model training, new behavioral experiments, or new attacks were performed. The main risk of the work is a false sense of safety created by an incomplete record or by immature probes; the manifest is therefore a supplementary decision structure, not a certification, and \st{unknown} remains a valid, visible state.

{\small
\setlength{\RaggedRightRightskip}{0pt plus 1fil}\RaggedRight
\bibliographystyle{unsrtnat}
\bibliography{refs}
}

\end{document}